\documentclass[11pt]{article}

\usepackage[a4paper,margin=25mm]{geometry}
\usepackage{booktabs}
\usepackage{graphicx}
\usepackage{xcolor}
\usepackage{amsmath,amssymb}
\usepackage{array}
\usepackage{longtable}
\usepackage{tabularx}
\usepackage{float}
\usepackage[numbers,sort&compress]{natbib}
\usepackage[hidelinks]{hyperref}

\definecolor{reportblue}{RGB}{35,75,125}
\hypersetup{colorlinks=true,linkcolor=reportblue,citecolor=reportblue,urlcolor=reportblue}
\hypersetup{pdftitle={Financial News and Next-Day Equity Returns},
  pdfauthor={Oleg Kharitonov and Aleksandr Algazinov}}
\newcommand{\NRows}{86,048}
\newcommand{\NTickers}{43}
\newcommand{\DateStart}{2017-01-04}
\newcommand{\DateEnd}{2023-12-27}
\newcommand{\PosRate}{51.7\%}

\newcommand{\NGroups}{16,862}
\newcommand{\MeanArticlesPerDay}{5.10}

\newcommand{\NNumFeatures}{187}
\newcommand{\TrainN}{60,171}
\newcommand{\ValN}{12,835}
\newcommand{\TestN}{12,774}
\newcommand{\TrainEnd}{2023-02-17}
\newcommand{\TestStart}{2023-07-27}
\newcommand{\TestEnd}{2023-12-27}
\newcommand{\MajorityAcc}{0.5176}

\newcommand{\BestNoTextAcc}{0.4760}
\newcommand{\BestTextOnlyAcc}{0.4960}
\newcommand{\BestTextFeatAcc}{0.5080}

\newcommand{\BestTextFeatBalAcc}{0.5081}
\newcommand{\TextFeatBalAccGain}{+0.0081}

\newcommand{\NTextConfigs}{32}

\newcommand{\NConfigsTotal}{36}

\newcommand{\AblationMaxDiff}{0.0600}
\newcommand{\AblationNModels}{4}
\newcommand{\AblationNSig}{2}
\newcommand{\AblationNSigHelped}{2}
\newcommand{\AblationBestModel}{CatBoost}
\newcommand{\AblationBestWith}{0.4734}
\newcommand{\AblationBestWithout}{0.5333}

\newcommand{\GroupedNoTextAcc}{0.6658}
\newcommand{\GroupedTextFeatAcc}{0.6543}

\newcommand{\GroupedTextGain}{-0.0115}
\newcommand{\TickerDayNoTextAcc}{0.5097}
\newcommand{\TickerDayTextFeatAcc}{0.5153}

\newcommand{\NBeatMajorityFDR}{0}
\newcommand{\NSigBetterFDR}{16}
\newcommand{\NSigWorseFDR}{1}

\newcommand{\ShuffleDeltaMax}{+0.0037}

\newcommand{\NCtrlIdentical}{3}
\newcommand{\NCtrlTargets}{4}

\newcommand{\RegRows}{84,337}
\newcommand{\RegTrainN}{59,031}
\newcommand{\RegValN}{12,561}
\newcommand{\RegTestN}{12,469}

\newcommand{\BestRegRTwoOS}{0.0012}

\newcommand{\NewsImportancePct}{0.00\%}
\newcommand{\NRegConfigs}{36}
\newcommand{\NPositiveRTwoOS}{4}

\newcommand{\RegRMSEDiff}{$-8.31\times 10^{-6}$}
\newcommand{\RegRMSEDiffCI}{$[-8.48\times 10^{-5},\,7.56\times 10^{-5}]$}
\newcommand{\RegRMSEDiffP}{0.815}
\newcommand{\RegRMSEBootstrapClusters}{94}

\newcommand{\LCSmallShare}{10\%}

\newcommand{\LCPoints}{42}
\newcommand{\LCNAboveHalf}{12}
\newcommand{\LCNoTextSmall}{0.4722}
\newcommand{\LCNoTextFull}{0.4697}

\newcommand{\LCTextSmall}{0.4995}
\newcommand{\LCTextFull}{0.4779}

\newcommand{\LCNoTextRTwoOSMin}{-0.01793}
\newcommand{\LCNoTextRTwoOSMax}{+0.00352}
\newcommand{\LCNoTextRTwoOSSpread}{0.02145}
\newcommand{\LCNPositiveRTwoOS}{9}
\newcommand{\RegImportanceNCats}{25}
\newcommand{\RegImportanceNZero}{19}

\newcommand{\NRegCtrlTargets}{4}
\newcommand{\NRegCtrlIdentical}{3}
\newcommand{\RegPlaceboMethod}{tf-idf-svd}
\newcommand{\RegPlaceboReal}{+0.00121}
\newcommand{\RegPlaceboShuffled}{+0.00194}

\newcommand{\RegPlaceboRealTrees}{4}
\newcommand{\RegPlaceboShuffledTrees}{9}

\newcommand{\LLMOpusName}{Opus 5}

\newcommand{\LLMOpusAcc}{0.5317}
\newcommand{\LLMOpusBalAcc}{0.5215}
\newcommand{\LLMOpusMCC}{+0.0478}
\newcommand{\LLMOpusUpRate}{71.8\%}

\newcommand{\LLMOpusMonthCorr}{+0.268}
\newcommand{\LLMOpusVsMajority}{+0.0083}

\newcommand{\LLMOpusVsMajorityQ}{0.7583}
\newcommand{\LLMOpusVsMajorityCI}{[-0.0456, 0.0590]}
\newcommand{\LLMOpusReproN}{150}
\newcommand{\LLMOpusAgreement}{77.3\%}
\newcommand{\LLMOpusReproAccOne}{0.5733}
\newcommand{\LLMOpusReproAccTwo}{0.6133}
\newcommand{\LLMCerebrasName}{GPT-OSS 120B}

\newcommand{\LLMCerebrasAcc}{0.4650}
\newcommand{\LLMCerebrasBalAcc}{0.4666}
\newcommand{\LLMCerebrasMCC}{-0.0670}

\newcommand{\LLMCerebrasMonthCorr}{+0.322}
\newcommand{\LLMCerebrasVsMajority}{-0.0583}

\newcommand{\LLMCerebrasVsMajorityQ}{0.1155}
\newcommand{\LLMCerebrasVsMajorityCI}{[-0.1468, 0.0227]}

\newcommand{\LLMUniverseRows}{12,774}
\newcommand{\LLMUniverseTickerDays}{2,297}
\newcommand{\LLMSampleN}{600}

\newcommand{\LLMTextCap}{6,000}

\newcommand{\LLMPromptVersion}{direction-v1-forced-binary}

\newcommand{\FilterAnnotatedArticles}{3,000}
\newcommand{\FilterValidRate}{98.9\%}
\newcommand{\FilterDistilledArticles}{84,062}
\newcommand{\FilterRetainedShare}{3.47\%}

\newcommand{\FilterFinBERTRMSE}{0.015198}
\newcommand{\FilterNoTextRMSE}{0.015207}
\newcommand{\FilterRMSEGain}{0.00000983}
\newcommand{\FilterQNoText}{0.0115}

\newcommand{\FilterFinBERTBalAcc}{0.5045}
\newcommand{\FilterClfQNoText}{0.3380}
\newcommand{\FilterNSigClassification}{0}
\newcommand{\FilterWinnerTrees}{1}
\newcommand{\FilterControlTrees}{5}

\newcommand{\FilterNRepresentations}{4}
\newcommand{\RepNComparisons}{80}
\newcommand{\RepNAgree}{32}
\newcommand{\RepNSignFlip}{24}
\newcommand{\RepNSigRef}{12}
\newcommand{\RepNSigOurs}{6}
\newcommand{\RepNOverlap}{0}
\newcommand{\RepRefImprovement}{+9.8e-06}
\newcommand{\RepRefQNoText}{0.0115}
\newcommand{\RepRefVsRandom}{+3.6e-05}
\newcommand{\RepOursImprovement}{-2.6e-05}
\newcommand{\RepOursQNoText}{0.9552}
\newcommand{\RepOursVsRandom}{-3.6e-05}
\newcommand{\RepNFits}{50}
\newcommand{\RepNTreeAgree}{25}
\newcommand{\RepMaxTreeDiff}{149}

\newcommand{\missingnote}[1]{\textcolor{red}{\textbf{[\texttt{\detokenize{#1}} not generated]}}}
\newcommand{\inputgenerated}[1]{\IfFileExists{#1.tex}{\input{#1}}{\par\missingnote{#1.tex}\par}}
\newcommand{\figuregenerated}[3]{\begin{figure}[H]\centering
  \IfFileExists{#1}{\includegraphics[width=0.88\textwidth]{#1}}{\missingnote{#1}}
  \caption{#2}\label{#3}\end{figure}}

\newcolumntype{Y}{>{\raggedright\arraybackslash}X}

\title{\textbf{Financial News and Next-Day Equity Returns}\\[0.4em]
\large A Controlled Study of Text Representations,\\
Automatic News Selection, and LLM Forecasts}
\author{Oleg Kharitonov\\Tsinghua University\\\texttt{kharitonov.oe@gmail.com}
\and Aleksandr Algazinov\\HSE University\\\texttt{algazinovalexandr@gmail.com}}
\date{Technical Report\\November 29, 2026}

\begin{document}
\maketitle
\thispagestyle{empty}

\begin{abstract}
We develop and evaluate an end-to-end pipeline for measuring the contribution of financial news to
next-day equity forecasts. Using \NRows{} article--stock observations for \NTickers{} US companies,
we compare four text representations under a common chronological protocol. We also build an
automatic news-selection system that combines two large language models (LLMs) with local
classifiers, and compare direct LLM forecasts on the same \LLMSampleN{} stock-days. Across the main
classification grid, \NSigBetterFDR{} of \NTextConfigs{} text configurations outperform their
matched models without text embeddings after multiple-testing correction. Shuffled-text tests,
feature removal and repeated runs reveal three practical obstacles: scores depend strongly on the
temporal split, fitted models may ignore their text inputs, and filtering gains reverse across runs
with different model capacity. The study connects these findings to concrete evaluation
checks for news-based forecasting: verify that models use content, compare against strong
baselines, and test the stability of small gains. Code, reported results and reproduction
instructions are available in the
\href{https://github.com/AlgazinovAleksandr/ML4FinancialNews}{project repository}.
\end{abstract}

\clearpage
\begingroup
\hypersetup{linkcolor=black}
\tableofcontents
\endgroup
\clearpage

\section{Introduction}

Financial news provides information about earnings, acquisitions, management changes and other
events that can alter a company's value. Turning that information into a forecast is difficult.
The market may react before an article reaches a public feed, several articles may repeat the same
event, and a company may be mentioned without being the subject of the news. Research on news
novelty and the speed of price adjustment shows why the article's content, publication time and
forecast horizon must be considered together
\cite{tetlock2011allthenews,patell1984intraday,grossklussmann2011machines}.

For a researcher working with open datasets, the practical question is whether news adds useful
information to the market data already available. A higher score after adding text is insufficient
on its own: the model may still be worse than a simple baseline, or the improvement may depend on
how dates and repeated articles are split. Prior work offers several ways to extract a stronger
signal, including structured events, attention over news sequences and language-model forecasts
\cite{ding2015deep,hu2018chaotic,chatgpt_forecast}. These approaches motivate our experiments, but
their results do not establish what will work on a different corpus and target.

We address this problem with an end-to-end study of next-session direction and return prediction
for \NTickers{} large-cap US stocks, using \NRows{} article--stock observations from \DateStart{}
to \DateEnd{}. Our pipeline connects data preparation, text encoding, automatic news selection and
direct LLM forecasting within one experimental design. Five experiments measure both predictive
performance and its sensitivity to the information supplied, the temporal split and the fitted
model. This makes it possible to identify promising score differences and test what supports them.

Our contributions are:
\begin{itemize}
  \item \textbf{An end-to-end comparison of news representations.} We implement a consistent
  price and trading-calendar pipeline and compare four text representations for direction and
  return prediction. Shared chronological partitions, matched models and simple baselines make
  the comparisons inspectable and expose the difference between relative and absolute gains.
  \item \textbf{Empirical evidence on when text improvements are misleading.} In the main
  classification grid, \NSigBetterFDR{} of \NTextConfigs{} text configurations improve on their
  matched comparators after correction. Permutation, ablation, attribution and split tests show
  why this finding alone is insufficient: many fits do not respond to shuffled articles, and
  random splitting raises accuracy substantially without an advantage from text embeddings.
  \item \textbf{A news-selection pipeline without manual labeling.} Two independent LLM
  teachers score relevance and novelty; local linear models extend their labels across
  \FilterDistilledArticles{} canonical articles. We evaluate hard selection and continuous
  weighting against unfiltered news, random selection and shuffled weights, identifying
  aggregation and model-capacity issues that must be resolved before interpreting filter gains.
  \item \textbf{A shared benchmark for direct LLM forecasts and their stability.} Two
  general-purpose LLMs receive the same \LLMSampleN{} stock-day inputs with explicit dates removed.
  Baseline comparisons and repeated calls to one model measure both prediction performance and
  output variability, making model choice and repeatability explicit parts of the evaluation.
\end{itemize}

Together, these contributions provide a tested workflow and concrete diagnostics for assessing
news-based forecasts. In this corpus, the observed relative gains do not establish stable added
value over simple forecasting rules. The experiments explain the limits of that conclusion and
identify specific improvements to test, without extending it to every news source or horizon.

\section{Literature Review}

\subsection{News content, novelty and the reaction window}

Early studies connect textual tone with returns, trading volume and company fundamentals
\cite{tetlock2007giving,tetlock2008more}. Tetlock's analysis of repeated news shows that novelty
also matters: articles reporting old information should not be treated as equivalent to new
disclosures \cite{tetlock2011allthenews}. Chan studies different price dynamics following news and
no-news moves \cite{chan2003stock}, while Boudoukh et al. identify firm-specific news types and
relate them to volatility \cite{boudoukh2019information}. Jeon et al. examine the association between
news and stock-return jumps \cite{jeon2022news}. These studies help identify when news matters;
explaining a contemporaneous price move does not by itself establish a forecast of tomorrow's
direction.

Timing creates another distinction. Research on earnings announcements and automated news
analytics examines reactions at intraday frequencies
\cite{patell1984intraday,grossklussmann2011machines}. A daily close-to-close target may start after
much of a response has occurred or combine several unrelated events. This is a direct limitation
of our daily dataset, which lacks reliable intraday publication times. We therefore interpret our
results as a test of the available daily alignment, rather than a test of all news reaction windows.

\subsection{Event extraction, attention and automatic news selection}

Ding et al. replace unstructured text with events describing who did what to whom
\cite{news_data_old}. Their subsequent model learns event embeddings and uses a convolutional
network to represent short- and longer-term effects \cite{ding2015deep}. HAN-SPL addresses noisy
news through attention over articles and days, combined with self-paced training
\cite{hu2018chaotic}. StockNet jointly models ticker-specific tweets, historical prices and
time-dependent latent variables \cite{xu2018stocknet}. Its binary dataset excludes 38.72\% of
targets with small price changes. That choice changes the prediction task: accuracy on those
selected movements cannot be compared directly with accuracy on all daily directions.

Del Corro and Hoffart obtain relevance scores from the attention weights of a network trained on
price movements, avoiding manually annotated relevance labels \cite{delcorro2021relevance}.
Zhou et al. focus on detecting corporate events for trading \cite{zhou2021tradetheevent}.
CausalStock combines LLM-based news scoring with a model of time-dependent relationships among
stocks \cite{CausalStock}. These approaches learn selection from a prediction task, structure the
event, or model its propagation. Our filter tests a simpler alternative: independent LLM judgments
of relevance and novelty, followed by local label prediction. It does not reproduce the temporal or
cross-company mechanisms of those systems. This difference matters when interpreting a failed
filter as evidence about news selection more generally.

\subsection{Text representations and language-model forecasts}

Word2Vec, transformers, BERT and Sentence-BERT provide word and contextual text representations
\cite{mikolov2013word2vec,vaswani2017attention,bert,reimers2019sbert}. Financial language introduces
additional challenges: Loughran and McDonald show that general dictionaries can misclassify words
in financial documents \cite{loughran2011liability}. FinBERT models address the domain through
financial pretraining and sentiment tasks \cite{finbert_sentiment,finbert}; BloombergGPT extends
domain training to a large generative model \cite{BloombergGPT}. Better language representation,
however, still needs to be tested against the chosen financial target.

Lopez-Lira and Tang report predictive information in LLM assessments of headlines, distinguishing
initial reactions from subsequent drift and finding stronger drift effects for small stocks and
negative news \cite{chatgpt_forecast}. Guo and Hauptmann fine-tune text models for return prediction
and assess the resulting portfolios; their comparison depends on the investment universe
\cite{guo2024finetuning}. These are different settings from frozen encoders or forced daily calls
for large-cap stocks. PIXIU and FinBen broaden financial evaluation across tasks
\cite{xie2023pixiu,xie2024finben}; FinBen reports that forecasting remains difficult even when text
extraction performs well. Our experiments consequently separate three uses of language models:
encoding articles, selecting articles and directly predicting direction.

\subsection{Evaluation and limits of reported improvements}

Welch and Goyal document the difficulty of beating a historical-mean equity-premium forecast out
of sample, while Campbell and Thompson examine conditions under which small gains are possible
\cite{welch2008comprehensive,campbell2008predicting}. Gu et al. show the scope for machine learning
in a much richer asset-pricing setting \cite{gu2020empirical}. These results establish the value of
explicit baselines, but do not provide an expected score for a daily news classifier.

Work on time-series validation shows that evaluation choices depend on temporal dependence and
distribution change \cite{bergmeir2012crossvalidation,cerqueira2020evaluating}. Financial validation
also requires attention to overlapping information windows and leakage
\cite{lopezdeprado2018advances,kapoor2023leakage}. Searching many models or signals can produce
apparently significant findings by chance \cite{harvey2016cross,bailey2014pseudo,white2000reality}.
We use chronological evaluation, matched models, simple baselines and multiple-testing correction
to address these concerns. Placebo inputs and repeated fits then ask whether an observed gain can
be attributed to article content and whether it is stable enough to interpret.

\section{Problem Definition and Hypotheses}

The project asks whether information available in public financial news can improve prediction of
the next trading session for the associated company. Direction classification---whether the next
close is above the current close---is primary. Return regression is secondary and predicts the
next-session percentage change against the training-period mean.

The incremental question is more important than standalone score. A text model can be accurate
because of price momentum, market movement, class imbalance or temporal leakage while the article
contributes nothing. We therefore treat ``does text help?'' as a nested comparison: the same
predictor, observations and non-text features, with only the text block added or altered.

The hypotheses below organize the five experiments. Several hypotheses are tested together because
they share models and controls.

\begin{table}[H]
\centering\small
\caption{Hypotheses, interventions and final evidence status.}
\label{tab:hypothesis_register}
\begin{tabularx}{\textwidth}{p{0.05\textwidth}Y Y}
\toprule
ID & Hypothesis & Decisive test and status \\
\midrule
H1 & Adding text improves direction beyond the matched model and a simple baseline. &
Chronological paired grid plus majority comparison. \textit{Status: joint condition not met.} \\
H2 & Semantic encoders recover information missed by lexical representations. & Sentence-BERT and
FinBERT against TF-IDF--SVD and Word2Vec on identical folds. \textit{Status: not supported
consistently.} \\
H3 & Real content matters, so shuffling it should reduce performance. & Refit selected models after
permuting text across rows. \textit{Status: no consistent content advantage.} \\
H4 & Sentiment, emotion, text statistics and entity counts add value. & Remove all news-derived
numeric groups and refit. \textit{Status: contradicted for the strongest classifier.} \\
H5 & More training data improves the recovered signal. & Fixed-fold, recent-anchored learning curves.
\textit{Status: no consistent trend in the tested range.} \\
H6 & A small salient minority is diluted by the broad news stream. & LLM gate against no-text,
unfiltered, random-coverage and shuffled-weight controls. \textit{Status: classification null;
regression non-reproducible.} \\
H7 & A general-purpose LLM can reason directly from a day's news. & Two LLMs on the same frozen,
date-blinded ticker-day sample. \textit{Status: no reliable majority gain.} \\
\bottomrule
\end{tabularx}
\end{table}

\section{Data and Implementation}

\subsection{Dataset and features}

The classification corpus contains \NRows{} article--ticker observations spanning \DateStart{}
through \DateEnd{} and covering \NTickers{} large-cap US equities. A multi-company article appears
once for each associated ticker. The panel contains \NGroups{} ticker-days, or
\MeanArticlesPerDay{} article rows per ticker-day on average, and the positive-class rate is
\PosRate{}. Regression removes extreme target observations and operates on \RegRows{} rows.

The news data come from the public
\href{https://huggingface.co/datasets/felixdrinkall/financial-news-dataset}{\texttt{financial-news-dataset}}
corpus released by Felix Drinkall and collaborators~\cite{dataset}. We combine this corpus with
public daily OHLCV data, an S\&P~500 index series and public company metadata. This permits inspection but also creates central limitations: one editorial
source, no reliable intraday publication timestamp, daily prices, limited point-in-time universe
information and no independent external news feed.

The structured matrix contains \NNumFeatures{} columns after encoding: OHLCV, trailing returns and
directions, volume changes, market returns, alpha, momentum, volatility, calendar indicators,
sector and ticker indicators, company metadata, entity counts, sentiment, emotion and text
statistics. In the main grid, \emph{no text} means no text embedding; it still includes numeric
features derived from news. Section~\ref{sec:content_controls} separately removes those groups
to distinguish their contribution from that of market features.

The article field concatenates title, description and body. Four representation families are
tested: TF-IDF followed by truncated SVD, Word2Vec, Sentence-BERT and FinBERT. TF-IDF and Word2Vec
are fit only on training text. Transformer encoders are frozen and cached.

\subsection{Price consistency and row alignment}

An audit found that the superseded dataset mixed adjusted and unadjusted price scales. Lagged
features came from split- and dividend-adjusted market data while current and target prices came
from raw fields in the news dataset. Ratios combining those scales produced impossible values. The
old target also sometimes resolved ``next day'' as a calendar date rather than the next trading
observation and did not use one price definition.

These are not cosmetic issues. A model can exploit a scale or calendar artifact while producing a
plausible score. The earlier result path was discarded and version~3 rebuilt every price quantity
from one source on each ticker's trading calendar.

The corrected notebook enforces that current, lagged, previous and next-session quantities share
one source; prior and future observations resolve on the trading calendar; price-position and
return features remain plausible; future target columns are excluded before modeling; and
assertions stop execution when these relationships fail.

Version~3 is the only dataset used by the current modeling, filtering and
serving code. Earlier results remain only for provenance.

The v3 parquet did not pin physical row order, while old caches and prediction arrays used row
positions. A regenerated parquet could contain identical observations in another order and pair a
vector with the wrong article. The current alignment utility constructs stable identities from
ticker, date and content hash, recovers the permutation and verifies target agreement. The
direct-LLM sample builder additionally checks test labels against saved predictions. This prevents
silent corruption, but future datasets should persist deterministic order and row identifiers at
creation time.

\section{Experiments and Insights}
\label{sec:experiments}

\subsection{Experimental Protocol}

Classification uses \TrainN{} training rows, \ValN{} validation rows and \TestN{} test rows.
Training ends on \TrainEnd{}; the test period runs from \TestStart{} through \TestEnd{}.
Regression uses \RegTrainN{}, \RegValN{} and \RegTestN{} rows after tail trimming. Splits are
chronological, balanced approximately by row volume and separated by a purge gap. Validation
selects settings and early stopping; test is reserved for reporting.

The grid combines the text representations with logistic or linear regression, K-nearest
neighbors, a decision tree and CatBoost, depending on task. Three conditions isolate information:
no text embedding; text only; and text plus the structured feature matrix. Text-plus-features is
paired with the same predictor's no-text arm. Text-only is evaluated separately because it replaces
the structured input rather than adding to it.

Classification references the majority rule and a persistence rule. Regression uses the training
mean. Additional controls shuffle text, remove news-derived numeric features, collapse article rows
to ticker-days, select random news at matched coverage and shuffle filtering weights. Simple
baselines test whether the model improves on a naive forecast; matched models isolate the effect
of adding text.

Classification reports accuracy, balanced accuracy, macro F1, ROC--AUC, MCC and predicted positive
rate. Paired direction comparisons use McNemar; Pesaran--Timmermann checks directional skill.
Regression reports RMSE, MAE, $R^2_{OS}$, direction and information coefficient. Nested regression
comparisons use Clark--West; non-nested loss comparisons use Diebold--Mariano with the
Harvey--Leybourne--Newbold correction. Filtering and direct-LLM analyses cluster by trading date.
Test families use Benjamini--Hochberg false discovery rate (FDR) correction. Adjusted values are
reported as $q$.

A claim of added predictive value requires improvement over the matched model, the relevant simple
baseline and the placebo control, with appropriate correction for multiple comparisons. Failure to
meet these conditions limits the claim we can make about this design; it does not prove that no
predictive relationship exists.

\subsection{Experiments}

The five experiments move from the main forecasting comparison to explanations for its results,
then test news selection and direct LLM prediction. Each experiment states its question, method,
results and the insight supported by those results.

\subsubsection{Experiment 1: adding text to direction and return forecasts}
\label{sec:main_comparison}

\paragraph{Question.}
Does text improve forecasts beyond both the same model without embeddings and a simple baseline?
Does a contextual encoder provide more useful information than a lexical representation?

\paragraph{Method.}
We compare the four text representations in the three feature conditions on identical chronological
partitions. Classification settings are selected by validation balanced accuracy; regression
settings are selected by validation RMSE. The reference forecasts are the majority direction and
the training-period mean return.

\paragraph{Results.}
The classification comparison first establishes performance relative to the majority baseline.
\begin{table}[H]
\centering
\small
\caption{Next-Day Direction Classification on the Chronological Split. Best configuration per feature set, selected on validation balanced accuracy.}
\label{tab:clf_headline}
\resizebox{\textwidth}{!}{%
\begin{tabular}{lllrrrrr}
\toprule
Feature set & Text & Model & Accuracy & Balanced acc. & Macro F1 & ROC--AUC & MCC \\
\midrule
majority class & -- & -- & 0.5176 & 0.5000 & 0.3411 & -- & 0.0000 \\
persistence & -- & -- & 0.4836 & 0.4839 & 0.4835 & -- & -0.0321 \\
no-text & none & KNN & 0.4760 & 0.4748 & 0.4746 & 0.4653 & -0.0505 \\
text+features & bert & CatBoost & 0.5080 & 0.5081 & 0.5079 & 0.5036 & 0.0163 \\
text-only & finbert & KNN & 0.4960 & 0.4959 & 0.4958 & 0.4960 & -0.0082 \\
\bottomrule
\end{tabular}%
}
\end{table}

The majority rule achieves \MajorityAcc{} accuracy. The validation-selected no-text model reaches
\BestNoTextAcc{}, the text-only model \BestTextOnlyAcc{}, and the combined model
\BestTextFeatAcc{}. None of the \NConfigsTotal{} configurations exceeds the majority rule in
test accuracy.

In balanced accuracy, however, the combined BERT--CatBoost model beats the majority baseline:
\BestTextFeatBalAcc{} versus 0.5000, a difference of \TextFeatBalAccGain{}. This metric gives
equal weight to recall for upward and downward moves, highlighting the combined model's more
balanced performance across the two directions. This is an observed metric improvement; the
McNemar comparisons reported below test raw accuracy rather than balanced accuracy.

\begin{table}[H]
\centering
\small
\setlength{\tabcolsep}{4pt}
\caption{Distance From the Majority-Class Rule. The 12 configurations closest to the
rule, of 36 trained; the remainder fall further below it. $q$ is the
Benjamini--Hochberg-adjusted McNemar value. No configuration is above the rule, so no
$q$ can support a claim of skill.}
\label{tab:clf_majority_gap}
\begin{tabular}{lllrrr}
\toprule
Feature set & Representation & Model & Acc. & $\Delta$ vs.\ maj. & $q$ \\
\midrule
text-only & bert & LogisticRegression & 0.5153 & -0.0023 & 0.7110 \\
text-only & bert & CatBoost & 0.5146 & -0.0030 & 0.5047 \\
text+features & tf-idf-svd & DecisionTree & 0.5096 & -0.0080 & 0.0839 \\
text+features & bert & CatBoost & 0.5080 & -0.0096 & 0.1361 \\
text-only & finbert & LogisticRegression & 0.5046 & -0.0130 & 0.0340 \\
text-only & bert & KNN & 0.5027 & -0.0150 & 0.0174 \\
text-only & word2vec & DecisionTree & 0.5023 & -0.0153 & 0.0153 \\
text+features & finbert & KNN & 0.5004 & -0.0172 & 0.0077 \\
text-only & tf-idf-svd & DecisionTree & 0.4990 & -0.0186 & 0.0273 \\
text-only & bert & DecisionTree & 0.4989 & -0.0187 & 0.0040 \\
text+features & word2vec & KNN & 0.4973 & -0.0204 & 0.0007 \\
text-only & finbert & CatBoost & 0.4962 & -0.0214 & 0.0001 \\
\bottomrule
\end{tabular}
\end{table}

\NSigBetterFDR{} of \NTextConfigs{} text configurations beat their matched no-text predictor after
FDR correction, while \NSigWorseFDR{} is worse. In raw accuracy, \NBeatMajorityFDR{} significantly
beat the majority rule.

For return regression, we ask whether the same text representations reduce forecast error.

\begin{table}[H]
\centering
\small
\caption{Next-Day Return Regression on the Chronological Split. Best configuration per feature set, selected on validation RMSE. $R^2_{OS}$ is measured against the training-period mean.}
\label{tab:reg_headline}
\resizebox{\textwidth}{!}{%
\begin{tabular}{lllrrrrr}
\toprule
Feature set & Text & Model & RMSE & MAE & $R^2_{OS}$ & Direction acc. & IC \\
\midrule
historical mean & -- & -- & 0.015673 & 0.011730 & 0.000000 & 0.516617 & 0.000000 \\
no-text & none & CatBoost & 0.015672 & 0.011732 & 0.000145 & 0.518153 & 0.002644 \\
text+features & tf-idf-svd & CatBoost & 0.015664 & 0.011734 & 0.001205 & 0.513948 & 0.036336 \\
text-only & finbert & CatBoost & 0.015769 & 0.011808 & -0.012246 & 0.498019 & -0.036851 \\
\bottomrule
\end{tabular}%
}
\end{table}

Only \NPositiveRTwoOS{} of \NRegConfigs{} configurations attain positive $R^2_{OS}$, and the
maximum is \BestRegRTwoOS{}. For the validation-selected combined model, RMSE minus the matched
no-text RMSE is \RegRMSEDiff{}, with a date-clustered 95\% bootstrap interval
\RegRMSEDiffCI{} over \RegRMSEBootstrapClusters{} test dates ($p=\RegRMSEDiffP$).
Clark--West can reject for a nested model with
negative realized $R^2_{OS}$ because it tests incremental content after a nesting adjustment, not
whether realized test RMSE is practically lower.

\paragraph{Insight.}
The combined classifier improves on the majority baseline in balanced accuracy and macro F1,
while remaining below it in raw accuracy. These metrics describe different properties: balanced
accuracy weights recall for both directions equally, whereas raw accuracy reflects their observed
frequencies. The regression interval spans zero, so its small point estimate does not establish a
reliable improvement. No representation wins consistently across tasks. The next experiment tests
whether the fitted models use article content at all.

\subsubsection{Experiment 2: testing whether article content drives predictions}
\label{sec:content_controls}

\paragraph{Question.}
Would a model lose predictive performance if articles were assigned to the wrong observations or
news-derived numeric features were removed?

\paragraph{Method.}
We refit the selected models with text shuffled across rows, remove sentiment, emotion, text
statistics and entity counts in a separate ablation, and inspect feature-group importance in the
selected combined regressor. The shuffle disrupts the correspondence between an article and its
target while retaining the available text. Early stopping is applied separately to each fit, so
different retained tree counts must be considered when interpreting the comparison.

\paragraph{Results.}
The permutation control leaves most selected predictors unchanged.
\begin{table}[H]
\centering
\small
\setlength{\tabcolsep}{4pt}
\caption{Regression Permutation Control. Each representation's best model, refitted with
article text shuffled across rows. \emph{Trees} is the actual number of trees retained
by early stopping. Where the two models keep the same rounds they also produce identical
predictions; where they do not, the placebo forecasts better.}
\label{tab:reg_placebo}
\begin{tabular}{lrrrrrc}
\toprule
& \multicolumn{2}{c}{$R^2_{OS}$} & & \multicolumn{2}{c}{Trees} & \\
\cmidrule(lr){2-3}\cmidrule(lr){5-6}
Representation & Real & Shuffled & $\Delta$ & Real & Shuf. & Identical \\
\midrule
word2vec & -0.00121 & -0.00121 & +0.00000 & 2 & 2 & yes \\
bert & +0.00040 & +0.00040 & +0.00000 & 1 & 1 & yes \\
finbert & -0.00337 & -0.00337 & +0.00000 & 5 & 5 & yes \\
tf-idf-svd & +0.00121 & +0.00194 & -0.00073 & 4 & 9 & no \\
\bottomrule
\end{tabular}
\end{table}

For \NRegCtrlIdentical{} of \NRegCtrlTargets{} regression representations, real and shuffled text
produce identical predictions. For \RegPlaceboMethod{}, real text reaches \RegPlaceboReal{}
$R^2_{OS}$ while shuffled text reaches \RegPlaceboShuffled{}. Early stopping retains
\RegPlaceboRealTrees{} and \RegPlaceboShuffledTrees{} rounds, respectively. The placebo matches or
exceeds every real-text regression arm descriptively. The one non-identical pair retains unequal
capacity, so it does not establish that shuffled text is superior; it establishes that
real text has not won a capacity-controlled placebo comparison. In classification, the largest
real-minus-shuffled difference is \ShuffleDeltaMax{}, with \NCtrlIdentical{} of \NCtrlTargets{}
controls unchanged.

\begin{table}[H]
\centering
\small
\caption{Ablation of News-Derived Numeric Features (Sentiment, Emotion, Text Statistics, Entity Counts).}
\label{tab:clf_ablation}
\begin{tabular}{lrrrrl}
\toprule
Model & With news features & Without & $\Delta$ & McNemar $p$ & Sig. \\
\midrule
CatBoost & 0.4734 & 0.5333 & -0.0600 & 0.0000 & *** \\
LogisticRegression & 0.4876 & 0.4969 & -0.0093 & 0.0006 & *** \\
KNN & 0.4760 & 0.4782 & -0.0023 & 0.5759 &  \\
DecisionTree & 0.4935 & 0.4928 & 0.0007 & 0.5476 &  \\
\bottomrule
\end{tabular}
\end{table}

Removing sentiment, emotion, text statistics and entity counts improves the best ablated
\AblationBestModel{} from \AblationBestWith{} to \AblationBestWithout{}. Of
\AblationNModels{} predictors, \AblationNSig{} change significantly and all
\AblationNSigHelped{} significant changes favor removal. The maximum effect is
\AblationMaxDiff{}, larger than the debated text gains.

\begin{table}[H]
\centering
\small
\caption{Model Importance by Feature Group.}
\label{tab:reg_importance}
\begin{tabular}{lrr}
\toprule
category & importance & pct \\
\midrule
sp500\_returns & 31.8040 & 31.8040 \\
momentum & 31.5150 & 31.5150 \\
lag\_sp500 & 18.9880 & 18.9880 \\
calendar & 6.1080 & 6.1080 \\
sp500\_directions & 5.9660 & 5.9660 \\
curr\_ohlcv & 5.6180 & 5.6180 \\
alpha & 0.0000 & 0.0000 \\
price\_range & 0.0000 & 0.0000 \\
ticker & 0.0000 & 0.0000 \\
text\_stats & 0.0000 & 0.0000 \\
text\_embedding & 0.0000 & 0.0000 \\
sp500\_current & 0.0000 & 0.0000 \\
sentiment & 0.0000 & 0.0000 \\
sector & 0.0000 & 0.0000 \\
lag\_volumes & 0.0000 & 0.0000 \\
price\_momentum & 0.0000 & 0.0000 \\
lag\_returns & 0.0000 & 0.0000 \\
lag\_prices & 0.0000 & 0.0000 \\
lag\_directions & 0.0000 & 0.0000 \\
hist\_volatility & 0.0000 & 0.0000 \\
emotion & 0.0000 & 0.0000 \\
dow & 0.0000 & 0.0000 \\
company\_meta & 0.0000 & 0.0000 \\
company\_counts & 0.0000 & 0.0000 \\
volume\_changes & 0.0000 & 0.0000 \\
\bottomrule
\end{tabular}
\end{table}

The selected combined regressor assigns \NewsImportancePct{} of native importance to news groups.
It assigns zero to \RegImportanceNZero{} of \RegImportanceNCats{} categories, consistent with a
shallow fit using a small subset of the available inputs.

\paragraph{Insight.}
Supplying text features does not ensure that the trained model uses them. Identical predictions
after shuffling and zero importance for news groups show that several fits are effectively driven
by structured market features. Feature removal can even improve accuracy. Conversely, the
unequal-capacity placebo comparison cannot prove that irrelevant text is better: it leaves text
selection and model complexity entangled. A follow-up should hold the number of boosting rounds
fixed across real and shuffled inputs before drawing a stronger conclusion about their content.

\subsubsection{Experiment 3: sensitivity to splitting, aggregation and training size}
\label{sec:robustness}

\paragraph{Question.}
Do the results change because of the evaluation split, repeated article-level targets, or the
amount of training data?

\paragraph{Method.}
We compare chronological evaluation with a random split that keeps each ticker-day together,
repeat the task with one observation per ticker-day, and build learning curves using progressively
larger recent portions of the training period. Validation and test periods remain fixed in the
learning curves. Increasing the training window also includes older market conditions, so this
comparison changes both sample size and historical coverage.

\paragraph{Results.}
The largest accuracy increase occurs when the chronological split is replaced by a random split.
\begin{table}[H]
\centering
\small
\caption{Robustness: Group-Aware Random Split.}
\label{tab:clf_grouped}
\resizebox{\textwidth}{!}{%
\begin{tabular}{lllrrrrr}
\toprule
Feature set & Text & Model & Accuracy & Balanced acc. & Macro F1 & ROC--AUC & MCC \\
\midrule
no-text & none & CatBoost & 0.6658 & 0.6616 & 0.6618 & 0.7183 & 0.3235 \\
text+features & tf-idf-svd & CatBoost & 0.6543 & 0.6506 & 0.6506 & 0.7169 & 0.3011 \\
text-only & word2vec & KNN & 0.5219 & 0.5189 & 0.5186 & 0.5235 & 0.0377 \\
\bottomrule
\end{tabular}%
}
\end{table}

Discarding chronology while grouping ticker-days raises the best no-text accuracy to
\GroupedNoTextAcc{} and combined accuracy to \GroupedTextFeatAcc{}. The combined arm is still
\GroupedTextGain{} relative to no text. The jump occurs without an advantage from text embeddings.
It is consistent with interleaved market regimes, serial dependence and shared date-level variables,
although this comparison does not isolate their individual effects.

\begin{table}[H]
\centering
\small
\caption{Robustness: one row per ticker-day instead of per article. Configurations are ordered by validation balanced accuracy; the complete metric set is retained in the experiment output.}
\label{tab:clf_tickerday}
\resizebox{\textwidth}{!}{%
\begin{tabular}{llrrrrr}
\toprule
Feature set & Model & Val. balanced acc. & Test acc. & Test balanced acc. & ROC--AUC & MCC \\
\midrule
text+features & KNN & 0.5246 & 0.5153 & 0.5149 & 0.5214 & 0.0298 \\
no-text & KNN & 0.5198 & 0.5097 & 0.5092 & 0.5066 & 0.0183 \\
text-only & CatBoost & 0.5101 & 0.5248 & 0.5261 & 0.5279 & 0.0521 \\
text-only & KNN & 0.5058 & 0.4863 & 0.4852 & 0.4803 & -0.0296 \\
text-only & Logistic Regression & 0.4988 & 0.4994 & 0.5017 & 0.5034 & 0.0034 \\
no-text & CatBoost & 0.4958 & 0.4800 & 0.4754 & 0.4773 & -0.0500 \\
text+features & CatBoost & 0.4926 & 0.5188 & 0.5268 & 0.5172 & 0.0566 \\
text-only & Decision Tree & 0.4926 & 0.5161 & 0.5081 & 0.4987 & 0.0172 \\
no-text & Decision Tree & 0.4920 & 0.5232 & 0.5092 & 0.5214 & 0.0224 \\
text+features & Decision Tree & 0.4920 & 0.5232 & 0.5092 & 0.5215 & 0.0224 \\
no-text & Logistic Regression & 0.4900 & 0.5125 & 0.5209 & 0.5312 & 0.0444 \\
text+features & Logistic Regression & 0.4843 & 0.5141 & 0.5205 & 0.5260 & 0.0423 \\
\bottomrule
\end{tabular}
}
\end{table}

At the return's natural ticker-day unit, the best no-text arm reaches \TickerDayNoTextAcc{} and the
best combined arm \TickerDayTextFeatAcc{}. Aggregation reduces pseudo-replication, but ranks remain
model-sensitive and the filtering experiment later removes apparent clustered significance.

The learning curves then test whether a larger training window produces more consistent gains.

\begin{table}[H]
\caption{Learning Curves for Recent-Anchored Training Subsets. Validation and test folds are
held fixed; each row refits on the most recent share of the training fold. Text arms use
FinBERT. Balanced accuracy is compared against 0.5 (the majority rule) and $R^2_{OS}$
against the historical mean.}
\label{tab:learning_curve}
\centering
\scriptsize
\setlength{\tabcolsep}{3.0pt}
\begin{tabular}{rrrrrrrrrr}
\toprule
& & \multicolumn{4}{c}{Balanced accuracy} & \multicolumn{4}{c}{$R^2_{OS}$} \\
\cmidrule(lr){3-6}\cmidrule(lr){7-10}
Share & $n$ & No text & Text & TD unf. & TD filt. & No text & Text & TD unf. & TD filt. \\
\midrule
10\% & 6,017 & 0.4722 & 0.4995 & 0.5015 & 0.5012 & +0.00352 & -0.00123 & -0.00187 & -0.00595 \\
20\% & 12,034 & 0.4551 & 0.4657 & 0.4657 & 0.4657 & -0.01793 & -0.01063 & -0.01641 & -0.01261 \\
40\% & 24,068 & 0.4898 & 0.5306 & 0.5306 & 0.5306 & -0.00164 & -0.00404 & -0.00404 & -0.00404 \\
60\% & 36,103 & 0.4771 & 0.4452 & 0.4452 & 0.4452 & -0.00282 & -0.00401 & -0.00401 & -0.00401 \\
80\% & 48,137 & 0.4618 & 0.4745 & 0.4618 & 0.4901 & -0.00095 & -0.00323 & -0.00704 & +0.00091 \\
100\% & 60,171 & 0.4697 & 0.4779 & 0.5012 & 0.5137 & +0.00015 & -0.00337 & +0.00002 & -0.00337 \\
\bottomrule
\end{tabular}
\end{table}

Across \LCPoints{} fits, \LCNAboveHalf{} exceed one-half balanced accuracy and
\LCNPositiveRTwoOS{} attain positive $R^2_{OS}$, but neither count increases consistently with
training size. No-text balanced accuracy moves from \LCNoTextSmall{} at \LCSmallShare{} to
\LCNoTextFull{} at full size; the combined arm moves from \LCTextSmall{} to \LCTextFull{}.
No-text $R^2_{OS}$ spans \LCNoTextRTwoOSMin{} to \LCNoTextRTwoOSMax{}, a range of
\LCNoTextRTwoOSSpread{} that exceeds the main text effect.

\figuregenerated{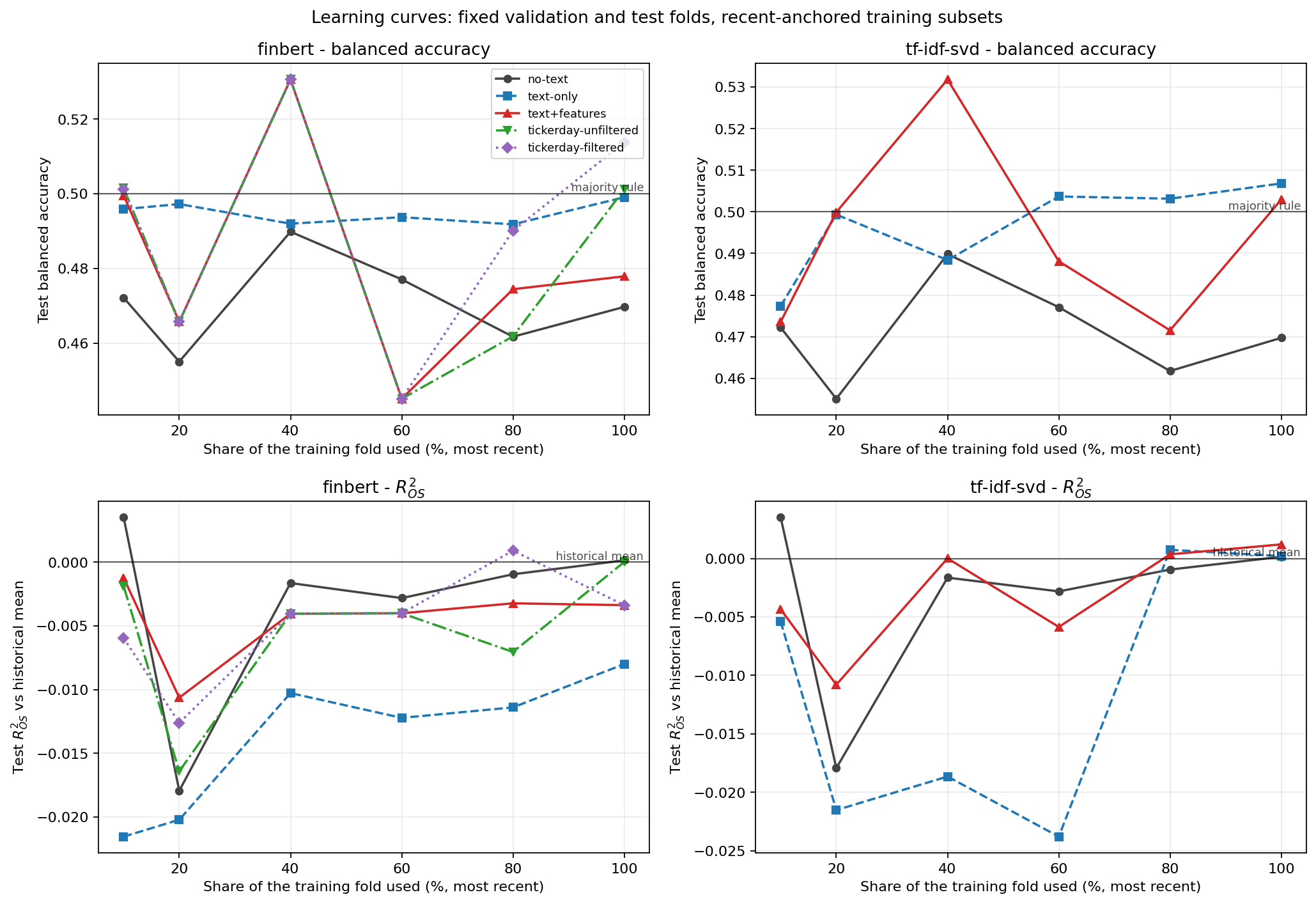}{Fixed-Fold Learning Curves With Recent-Anchored Training
Subsets.}{fig:learning_curve}
\figuregenerated{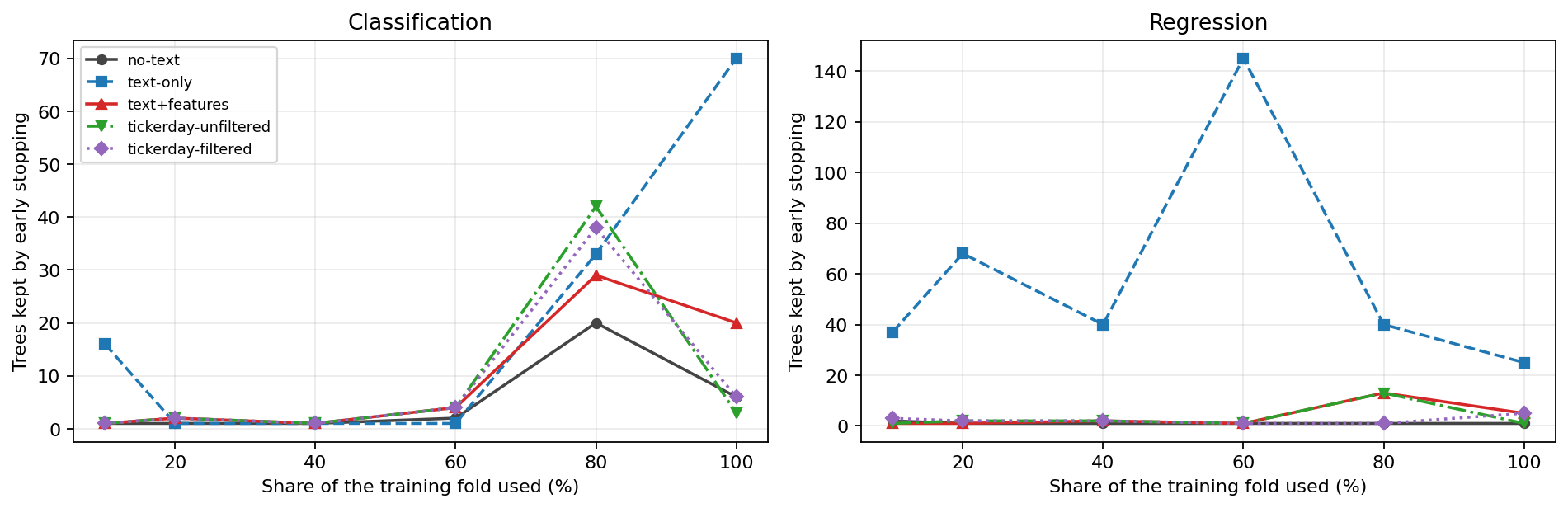}{Boosting Rounds Retained Across Training
Sizes.}{fig:learning_curve_capacity}

\paragraph{Insight.}
A large score increase under random splitting is not evidence of better forecasts on future dates,
especially when the model without text improves as much. Aggregating to ticker-days reduces
repeated targets but does not establish a stable text benefit. The learning curves provide no
consistent improvement from more available rows. Because larger windows also include older
regimes and change early-stopped capacity, they do not prove that additional well-matched data
would be useless; they show that increasing this training window alone does not solve the problem.

\subsubsection{Experiment 4: automatic news filtering and repeatability}
\label{sec:filtering}

\paragraph{Question.}
Is a small set of informative articles diluted by the broader news stream, and can an automatic
filter recover a more useful signal?

\paragraph{Method.}
We test selection without manual annotation or future returns in the labeling prompt. The pipeline
combines two LLM teachers with inexpensive local models and explicit controls for selection:

\begin{enumerate}
  \item Assign stable identifiers, collapse exact duplicates, compare near-duplicates against a
  past-only context and compute deterministic novelty.
  \item Draw a \FilterAnnotatedArticles{}-article active sample balancing audit coverage, event
  enrichment, diversity, uncertainty and predicted materiality.
  \item Ask Gemma and GPT-OSS independently for structured relevance, materiality, novelty, event,
  direction, horizon and evidence. \FilterValidRate{} pass structural and evidence validation.
  \item Train hashed unigram/bigram linear surrogates to imitate each teacher over
  \FilterDistilledArticles{} canonical articles. This is teacher mimicry, not ground truth.
  \item Aggregate teachers with penalties for invalidity and disagreement. The gate retains
  \FilterRetainedShare{} of canonical articles.
  \item Compare unfiltered, canonical-only, hard-filter, continuous-weight, random-coverage,
  shuffled-weight and no-text arms on fixed ticker-days and folds.
\end{enumerate}

\paragraph{Results.}
The initial fit suggests a small regression improvement, but the repeat run does not confirm it.
\begin{table}[H]
\caption{Automatic salience filtering on unique ticker-days. The candidate is the
LLM-novelty-weighted text representation combined with the original numeric features. Classification
uses McNemar; regression uses Clark--West against no text and Diebold--Mariano against non-nested
text controls. All $q$-values use Benjamini--Hochberg correction.}
\label{tab:news_filtering}
\centering
\scriptsize
\setlength{\tabcolsep}{3.0pt}
\begin{tabular}{lrrrr}
\toprule
Representation & Bal. acc. & RMSE & $q_{\mathrm{reg,no\ text}}$ & $q_{\mathrm{reg,unf.}}$ \\
\midrule
TF-IDF--SVD & 0.4718 & 0.015208 & 0.1512 & 0.4405 \\
Word2Vec & 0.4966 & 0.015206 & 0.2972 & -- \\
Sentence-BERT & 0.5031 & 0.015201 & 0.0642 & -- \\
FinBERT & 0.5045 & 0.015198 & 0.0115 & 0.0025 \\
\bottomrule
\end{tabular}
\end{table}

FinBERT reaches balanced accuracy \FilterFinBERTBalAcc{}, but its no-text comparison has
$q=\FilterClfQNoText$ and \FilterNSigClassification{} classification comparisons survive FDR.
Regression initially appears positive: RMSE \FilterFinBERTRMSE{} versus \FilterNoTextRMSE{}, an
improvement of \FilterRMSEGain{} with $q=\FilterQNoText$.

Three facts invalidate a content interpretation. The winner uses \FilterWinnerTrees{} boosting
round while a key control uses \FilterControlTrees{}. Continuous and hard weights are identical for
all \FilterNRepresentations{} regression representations because normalized aggregation erases
weight magnitude in common cases. Several representation families collapse to identical shallow
predictors. Gate quality is confounded with selected capacity on a flat validation curve.

The same experiment was rerun in a separate local environment against the same source data. Of
\RepNComparisons{} comparisons,
\RepNAgree{} reproduce to tolerance and \RepNSignFlip{} reverse sign. The first run contains
\RepNSigRef{} FDR-significant results, the second \RepNSigOurs{}, and overlap is \RepNOverlap{}.
Only \RepNTreeAgree{} of \RepNFits{} fits retain the same tree count; the largest difference is
\RepMaxTreeDiff{} rounds. The headline comparison changes from \RepRefImprovement{} against no
text with $q=\RepRefQNoText$ to \RepOursImprovement{} with $q=\RepOursQNoText$. Against random
coverage it changes from \RepRefVsRandom{} to \RepOursVsRandom{}.

\paragraph{Insight.}
Selecting articles that sound financially important is a different task from selecting information
that predicts the next close. Our filter shows no corrected classification gain, and the initial
regression result is withdrawn because it reverses on rerunning. The identical hard and continuous
weights also show that a weighting method must change the model's actual inputs to be a meaningful
intervention. At this effect size, changing retained model capacity can change the conclusion.
Relevance labels, aggregation and estimator stability therefore require separate tests; this result
does not isolate the filter as the sole cause of failure.

\subsubsection{Experiment 5: direct LLM direction prediction}
\label{sec:direct_llm}

\paragraph{Question.}
Can an LLM predict next-session direction directly from the day's news and market context when
the conventional models show little added value from text?

\paragraph{Method.}

The test fold contains \LLMUniverseRows{} article rows and \LLMUniverseTickerDays{} ticker-days. A
month-stratified sample of \LLMSampleN{} ticker-days is frozen for every model. Articles are
concatenated; explicit dates, years and weekdays are removed; prompt text is capped at
\LLMTextCap{} characters. The prompt includes ticker, sector, industry, market capitalization,
recent returns, same-day return and volatility, but no future return and no CatBoost forecast.
Each model must return a forced direction, probability-like confidence and structured assessment.

\LLMOpusName{} uses batched structured output. \LLMCerebrasName{} is called through Cerebras with
checkpointing, schema normalization, rate-limit backoff and one-item requests. Both use prompt
version \LLMPromptVersion{} and the same payload hash.

\paragraph{Results.}
The two LLMs differ in both accuracy and how often they predict an upward move.
\begin{table}[H]
\centering\small
\caption{Direct LLM Direction Calls on the Frozen Ticker-Day Sample. The two LLMs use
the same 600 date-blinded inputs. CatBoost values are descriptive scalar baselines stored
when the sample was frozen; paired inference against them is not reported because the
corresponding per-row prediction vectors were not committed.}
\label{tab:llm_direction_comparison}
\begin{tabular}{lrrrrrr}
\toprule
Arm & $n$ & Accuracy & Bal. acc. & MCC & Up rate & PT $p$ \\
\midrule
Opus 5 & 600 & 0.5317 & 0.5215 & +0.0478 & 0.718 & 0.2413 \\
GPT-OSS 120B & 600 & 0.4650 & 0.4666 & -0.0670 & 0.465 & 0.1006 \\
CatBoost no-text (frozen) & 600 & 0.4950 & -- & -- & 0.565 & -- \\
CatBoost unfiltered text (frozen) & 600 & 0.5117 & -- & -- & 0.588 & -- \\
Majority rule & 600 & 0.5233 & 0.5000 & +0.0000 & 1.000 & -- \\
\bottomrule
\end{tabular}
\end{table}

\begin{table}[H]
\centering\small
\caption{Paired Direct-LLM Comparisons Against the Majority Rule. Intervals resample the
91 trading-date clusters rather than treating 600 cross-sectional ticker-days as
independent. $q$ applies Benjamini--Hochberg correction to the two reproducible
direct-LLM-versus-majority tests reported here.}
\label{tab:llm_majority_inference}
\begin{tabular}{lrrrr}
\toprule
Model & $\Delta$ accuracy & McNemar $p$ & $q$ & Date-cluster 95\% CI \\
\midrule
Opus 5 & +0.0083 & 0.7583 & 0.7583 & [-0.0456, 0.0590] \\
GPT-OSS 120B & -0.0583 & 0.0577 & 0.1155 & [-0.1468, 0.0227] \\
\bottomrule
\end{tabular}
\end{table}

\LLMOpusName{} reaches accuracy \LLMOpusAcc{}, balanced accuracy \LLMOpusBalAcc{} and MCC
\LLMOpusMCC{}. Its majority gain is \LLMOpusVsMajority{}, with $q=\LLMOpusVsMajorityQ$ and
date-cluster interval \LLMOpusVsMajorityCI{}. It calls up on \LLMOpusUpRate{} of rows.

\LLMCerebrasName{} reaches accuracy \LLMCerebrasAcc{}, balanced accuracy
\LLMCerebrasBalAcc{} and MCC \LLMCerebrasMCC{}. Its majority difference is
\LLMCerebrasVsMajority{}, with $q=\LLMCerebrasVsMajorityQ$ and interval
\LLMCerebrasVsMajorityCI{}. Its calls are more balanced but anti-predictive on this sample.

Month-level realized/predicted up-rate correlation is \LLMOpusMonthCorr{} for Opus and
\LLMCerebrasMonthCorr{} for GPT-OSS. Date removal narrows direct recall but cannot remove dates
inferable from events. These are contamination diagnostics, not forecasting evidence.

Opus was repeated on \LLMOpusReproN{} ticker-days. Direction agreement is \LLMOpusAgreement{},
while accuracy changes from \LLMOpusReproAccOne{} to \LLMOpusReproAccTwo{}. This instability is
material relative to its full-sample majority margin.

The frozen manifest stores CatBoost scalar accuracies but not the original per-ticker-day vectors.
A later filtering reproduction overwrote local prediction arrays. The two LLM JSONs therefore
agree on frozen baseline scalars but do not derive CatBoost paired tests from the same vector. We
present those scalars descriptively and exclude inconsistent paired inference. The majority
comparison remains reproducible from committed labels and LLM outputs.

\paragraph{Insight.}
Direct language-model reasoning does not establish a reliable improvement over the majority rule
on this sample. The models produce different directional biases from the same inputs, and repeated
calls to Opus change many predictions. Choosing the best model or generation after observing
returns would overstate the evidence. A stronger test must specify the model in advance, repeat
generations, allow abstention and evaluate calibration. Removing explicit dates reduces one source
of historical recall but does not establish freedom from training-data contamination.

\section{Results}

Taken together, the experiments produce the following results:

\begin{itemize}
  \item In the main comparison, no configuration in the chronological classification grid exceeds the majority rule in
  raw accuracy, although the combined arm is more balanced across directions and has higher macro
  F1 than the majority predictor. Only \NPositiveRTwoOS{} of \NRegConfigs{} regression configurations have positive
  $R^2_{OS}$. The validation-selected matched RMSE difference is \RegRMSEDiff{}, with
  date-clustered interval \RegRMSEDiffCI{} and $p=\RegRMSEDiffP$.
  \item Shuffling text leaves most selected predictors unchanged. Removing news-derived numeric
  features improves the strongest classification model, and the only changing regression placebo
  comparison is confounded by unequal early-stopped capacity.
  \item Random group-aware splitting raises no-text accuracy to \GroupedNoTextAcc{}, without an
  advantage for the combined model. Ticker-day aggregation changes model rankings but does not
  establish a stable text benefit. Learning curves show no consistent improvement with larger
  training windows.
  \item The automatic salience gate retains \FilterRetainedShare{} of canonical articles but yields
  no FDR-significant classification gain. Its apparent regression result reverses in a separate
  local rerun and is therefore retracted.
  \item On the frozen direct-LLM sample, \LLMOpusName{} reaches \LLMOpusAcc{} accuracy and
  \LLMCerebrasName{} reaches \LLMCerebrasAcc{}; neither reliably beats the sample-specific
  majority rule.
\end{itemize}

The aggregate finding is scoped: for this open-source large-cap US corpus, next-close horizon and
tested representations, neither broad text, automatic filtering nor direct general-purpose LLM
reasoning produces stable incremental forecasting value under chronological evaluation and matched
controls. This does not rule out intraday effects, event-conditioned targets, volatility prediction
or better-timestamped proprietary feeds.

\section{Limitations and Future Work}
\label{sec:limitations}

The findings are limited by the data, model choices and available result artifacts. Each limitation
below identifies the corresponding next step. Checks possible with the existing corpus should
precede extensions requiring new data.

\begin{itemize}
  \item \textbf{News timing and forecast target.} Daily timestamps cannot reliably separate
  pre-market, intraday and after-close news; weekend and holiday articles also lack a clean
  same-date window. Responses documented at intraday frequencies may precede our forecast
  \cite{patell1984intraday,grossklussmann2011machines}. With existing data, test explicitly defined
  multi-day, abnormal-return and volatility targets. Testing immediate reaction requires reliable
  publication times and intraday prices.

  \item \textbf{Open-data coverage and company attribution.} One public corpus cannot separate
  editorial selection, syndication and provider latency. The \NTickers{} heavily covered firms do
  not form a point-in-time universe, leaving survivorship concerns. Multi-company articles are
  copied across tickers even when only one company is central. Automatic entity and event
  extraction can improve attribution within the current data; generalization to other providers,
  smaller firms and delisted stocks requires additional datasets.

  \item \textbf{Dependence and repeated testing.} Articles share ticker-day labels, and stocks on
  the same date share market shocks. Some main-grid tests do not account fully for this dependence.
  FDR correction also does not cover every exploratory choice or repeated use of the test period.
  Future comparisons should use ticker-days, cluster inference by date, and declare model families,
  selection rules and primary metrics before evaluation. A final claim needs an untouched period.

  \item \textbf{Representation and model capacity.} Frozen encoders truncate long inputs, and
  shallow early-stopped trees often do not use the text block. Learning curves vary both sample
  size and market history. Select capacity on validation, compare real and placebo inputs at the
  same tree count, and repeat specified seeds. Only then test longer-context aggregation or
  task-specific text-model training, with the same controls.

  \item \textbf{What the filter learns.} Only \FilterAnnotatedArticles{} articles receive direct
  LLM labels. Linear models imitate those judgments elsewhere, and textual salience is not a label
  of future price impact. Normalized weights can become equivalent to hard selection. Evaluate
  each stage separately, verify that weights change the aggregated inputs, and compare structured
  events, past-only price or volume weak labels, and temporal attention with the existing
  committee. Retain random-coverage and shuffled-weight controls.

  \item \textbf{Incomplete prediction provenance.} Row order changed between artifacts and some
  frozen baseline prediction vectors were not retained. This prevents parts of the paired
  inference from being reconstructed exactly. Store stable row IDs, targets and all predictions
  with split, feature, model and prompt hashes; reject scoring when those identities disagree.
  A repeat run should preserve earlier outputs rather than replace them.

  \item \textbf{LLM stability and application evaluation.} Historical information may be present
  in model training data; removing dates cannot rule this out. Hosted models may change, and
  forced direction prevents abstention. Repeat generations and report calibration, coverage and
  agreement on a frozen sample. The repository also implements a CatBoost-plus-LLM analysis agent
  with schema checks and an explicit LLM-only fallback, but its earlier evaluation failed because
  of parsing errors and endpoint quota. No valid end-to-end result is available. Outside finance,
  MATE provides an example of a modular multi-agent framework supporting LLM API calls and custom
  ML classifiers for accessibility-oriented modality conversion~\cite{mate}. A future test of our agent should
  compare quantitative-only, LLM-only and combined outputs for predictive performance, validity,
  latency and provider failures.

  \item \textbf{Economic value and external validation.} Accuracy and RMSE do not measure returns
  after trading costs. A candidate that passes statistical and repeatability checks still needs
  an independent period and, when available, another corpus. Any trading evaluation must account
  for transaction costs, slippage, turnover, borrowing, liquidity and capacity.
\end{itemize}

\section{Conclusion}

This study delivers an end-to-end comparison of financial-news representations, a news-selection
pipeline requiring no manual labels, and a shared evaluation of direct LLM forecasts. Across five
experiments, the common protocol makes it possible to examine where score improvements arise and
whether they can be attributed to article content.

Text improves \NSigBetterFDR{} of \NTextConfigs{} matched classification comparisons after
multiple-testing correction, but the main grid does not exceed the majority rule in accuracy.
The controls explain why both statements can hold: models may benefit relative to a weak
comparator while making little use of the text itself. Other tests identify strong sensitivity to
temporal splitting, no consistent benefit from expanding the training window, and a filtering gain
that reverses between runs with different retained model capacity. Direct LLM forecasts add
evidence on model-specific directional bias and output variability, without establishing a
reliable baseline advantage.

The practical contribution is a set of demonstrated checks for assessing small news-based gains:
test content dependence, retain simple and matched baselines, control model capacity and repeat
the comparison. These findings guide the next experiments on the existing corpus, particularly
alternative targets and relevance mechanisms with fully preserved prediction vectors. Better
publication times, broader coverage and independent evaluation remain necessary to assess other
horizons and economic value.

\bibliographystyle{ACM-Reference-Format}
\bibliography{references}

\end{document}